\documentclass{article}
\usepackage{algorithmic}
\usepackage{textcomp}
\usepackage{xcolor}
\usepackage{subcaption}
\usepackage{amssymb}
\usepackage{spconf,amsmath,graphicx,hyperref}
\usepackage{pifont}
\newcommand{\cmark}{\ding{51}}
\newcommand{\xmark}{\ding{55}}

\title{CTC-Based Token-to-Frame Knowledge Distillation \\ for End-to-End Speech Translation}
\name{Jianan Chen, Chenhui Chu, Tatsuya Kawahara}
\address{Kyoto University, School of Informatics, Kyoto, Japan\\
emails: chen.jianan.32d@st.kyoto-u.ac.jp, \{chu, kawahara\}@i.kyoto-u.ac.jp}
\begin{document}
%
\maketitle
\begin{abstract}

End-to-End Speech Translation (ST) relies on speech encoders to capture semantic information for target-language generation. Although pre-trained speech encoders provide strong acoustic representations, they often contain less semantic knowledge than text encoders trained on large-scale text data. Knowledge Distillation (KD) from text encoders offers a promising approach to transfer such knowledge to speech encoders. However, existing methods mainly rely on the sequence-level representations and discard token-level semantic features due to the lack of fine-grained alignment between speech frames and text tokens. In this work, we propose a CTC-based token-to-frame cross-modal KD framework for ST. We use alignment probabilities derived from Connectionist Temporal Classification (CTC) to align text tokens with speech frames. We then introduce a frame-level KD objective for fine-grained semantic knowledge transfer and further combine it with the conventional sequence-level objective. Experiments on Libri-Trans, CoVoST2, and MuST-C show better performance than conventional sequence-level KD. 
\end{abstract}
\section{Introduction}
\label{sec:intro}
Speech-to-Text Translation (ST) translates speech in a source language into text in a target language~\cite{sethiya2025end,xu-etal-2021-stacked}. A typical ST system consists of a speech encoder and a translation decoder, where the encoder converts speech into high-level representations and the decoder generates target-language text. Therefore, translation performance largely depends on whether the speech encoder captures sufficient semantic information. Although self-supervised (SSL) speech encoders provide effective acoustic and phonetic representations~\cite{baevski2020wav2vec20frameworkselfsupervised}, they generally encode less semantic knowledge than text encoders pre-trained on large-scale text corpora~\cite{choi24b_interspeech}.

Knowledge distillation (KD) provides a promising approach to transfer semantic knowledge from text encoders to speech encoders~\cite{duquenne2022speechmatrix,heffernan2024aligning}. In a common setting, a pre-trained text encoder serves as the teacher, and a speech encoder serves as the student. However, speech and text representations differ significantly in their sequence lengths along the time axis. This length mismatch makes direct token-to-frame knowledge transfer difficult. Consequently, many existing approaches rely on pooled sequence-level representations, which transfer global information but discard fine-grained token-level information.

To address this problem, we propose a CTC-based token-to-frame KD framework. Because Connectionist Temporal Classification (CTC) ~\cite{graves2006connectionist} models monotonic alignment between sequences of different lengths without explicit paired frame-token annotations, it naturally bridges the length mismatch between speech frames and text tokens. 

The main contribution of this work is a CTC-based token-to-frame representation distillation framework that transfers token-level semantic knowledge from text encoders to speech encoders without requiring external frame-level alignments or additional ASR components during inference. Experiments on Libri-Trans, CoVoST2, and MuST-C show that the proposed frame-level KD outperforms the conventional sequence-level KD, and combining frame and sequence-level distillation achieves the best results among all of the systems.
\begin{figure*}
    \centering
    \includegraphics[width=1.8\columnwidth]{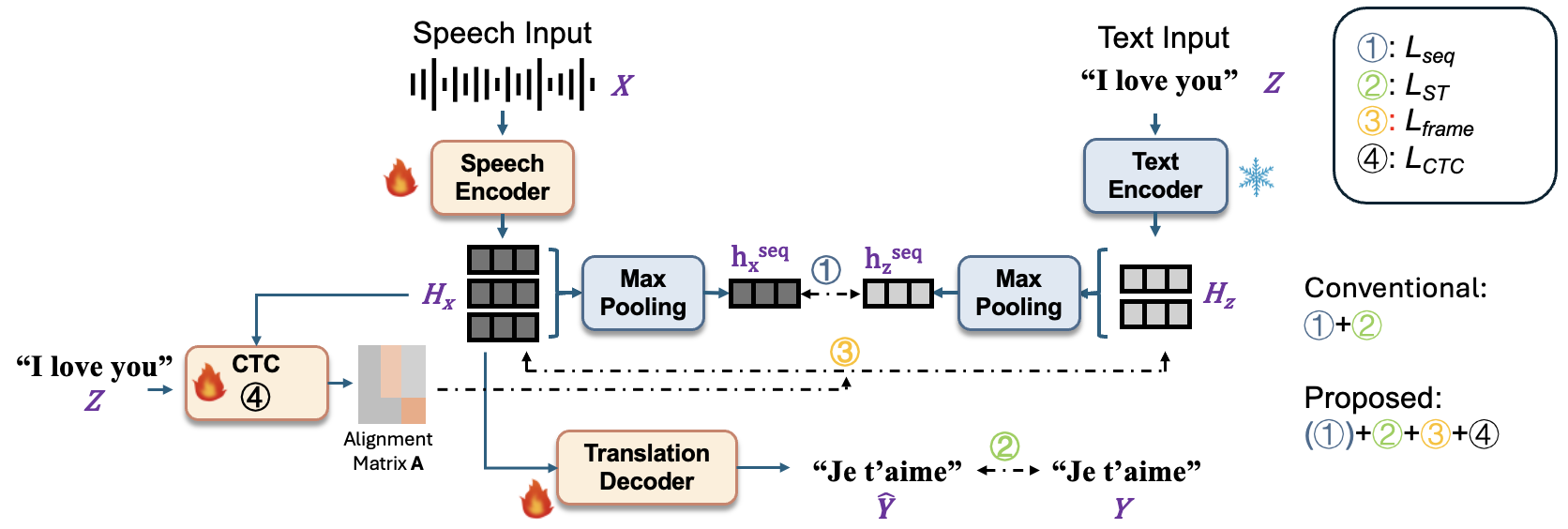}
    \caption{Overview of the conventional sequence-level KD framework and the proposed CTC-based token-to-frame KD framework. The conventional framework uses $L_{seq}$ and $L_{ST}$, while the proposed framework incorporates ${L_{frame}}$ and $L_{CTC}$ through CTC-based token-to-frame alignment ($L_{seq}$ loss is optional in the proposed method).}
    \label{fig:pipeline}
\end{figure*}

\vspace{-1.8em}
\section{Related Work}
\label{sec:related_works}

\subsection{Knowledge Distillation for Speech Translation}

Text-based models have been widely used to provide semantic knowledge for end-to-end ST. Gaido et al.~\cite{gaido2020end} and Liu et al.~\cite{liu2019endtoendspeechtranslationknowledge}
applied KD to transfer knowledge from MT models to end-to-end ST models. Zhang et al.~\cite{zhang2022speechut} proposed jointly modeling speech units and text to bridge speech and text representations. Zhang et al.~\cite{zhang2024speechlm} incorporated unpaired text data into pre-training to enhance linguistic information in speech representations. However, speech and text naturally have different lengths along the time axis. Speech encoders produce a long sequence of frame representations, while text encoders produce a much shorter sequence of token representations. 

To address the length mismatch problem, Duquenne et al.~\cite{duquenne2021multimodal} learned sentence-level speech and text embeddings in a shared semantic space. Khurana et al.~\cite{khurana2022samu} aligned pooled speech representations with sentence-level text embeddings to learn semantically aligned speech representations. These approaches transfer global semantic knowledge across modalities but do not preserve alignment between frames and tokens. Consequently, the fine-grained token-level semantic knowledge is largely discarded. This motivates a distillation method with finer-grained speech-text alignment.

\vspace{-1.8em}
\subsection{Fine-Grained Speech-Text Alignment}

Fine-grained speech-text alignment has been investigated at different granularities. McAuliffe et al.~\cite{mcauliffe2017montreal} developed the Montreal Forced Aligner (MFA), which estimates temporal boundaries between speech and transcript units using an acoustic model. Although forced alignment provides explicit frame-level alignment, it requires an external alignment procedure. Ouyang et al.~\cite{ouyang2023waco} proposed WACO, which aligns speech and text at the word level through contrastive learning. Zhang et al.~\cite{fcgcl} proposed a contrastive learning method to align unpaired speech and text representations at multiple granularities. Le et al.~\cite{le2023ctc} used optimal transport to reduce the gap between speech and text representations during cross-modal pre-training. These approaches exploit fine-grained alignment through contrastive learning or pre-training rather than KD during downstream ST training.


CTC models monotonic alignment between sequences of different lengths without requiring explicit paired token-frame annotations. These properties make CTC particularly suitable for aligning speech frames and text tokens directly from the model during end-to-end training without external tools. Bahar et al.~\cite{bahar2019comparative} and Yan et al.~\cite{yan-etal-2023-ctc} explored incorporating CTC-based objectives into ST by jointly training two tasks of ASR and ST. However, the direct use of CTC probabilities to model token-to-frame alignment for text-to-speech KD during downstream ST training has not yet been investigated.

\section{Proposed Methods}
\label{sec:methods}


\subsection{Sequence-Level Representation Distillation}
\label{sec:preliminaries}



As shown in Fig.~\ref{fig:pipeline}, given a sequence of speech frames $\mathbf{X}=(x_1,\ldots,x_S)$  of length $S$, an ST system outputs a sequence of target language tokens $\mathbf{Y}=(y_1,\ldots,y_T)$ of length $T$. The training of the ST model is commonly formulated as minimizing the cross-entropy loss $\mathcal{L}_{ST}$~\cite{sethiya2025end}. For cross-modal KD from text to speech, we additionally use the corresponding source-language transcript $\mathbf{Z}=(z_1,\ldots,z_N)$ of length $N$ ($N \ll S$). The speech encoder produces frame representations $\mathbf{H}_x\in\mathbb{R}^{S\times d}$, while the text encoder produces token representations $\mathbf{H}_z\in\mathbb{R}^{N\times d}$. The conventional sequence-level distillation approach first converts both sequences into fixed-dimensional vectors using max pooling
~\cite{conneau-etal-2017-supervised}:
\begin{equation}
\label{eq:sent_emb_max_pooling}
\mathbf{h}_{x}^{seq}=\max_{1\le i\le S}\mathbf{H}_x^{(i)}, \qquad
\mathbf{h}_{z}^{seq}=\max_{1\le i\le N}\mathbf{H}_z^{(i)}.
\end{equation}

The sequence-level representation loss is then defined as:

\begin{equation}
\label{eq:seq_cosine_loss}
\mathcal{L}_{seq}
=1-\cos(\mathbf{h}_{x}^{seq},\mathbf{h}_{z}^{seq}),
\end{equation}
where $\max(\cdot)$ denotes element-wise max pooling over the temporal dimension, $\cos(\cdot)$ denotes cosine similarity. 

The ST model is then jointly trained with:

\begin{equation}
\label{eq:st_seq}
\mathcal{L}
=
\lambda_{ST}\mathcal{L}_{ST}
+
\lambda_{seq}\mathcal{L}_{seq}.
\end{equation}

Although the encoders produce frame and token-level representations for utterances, only pooled sequence representations $h_x^{seq}$ and $h_z^{seq}$ are used. Consequently, token-level semantic information is mostly discarded.

\subsection{CTC-Based Token-to-Frame Alignment}
\label{sec:ctc_alignment}

Since speech frame sequences are typically much longer than corresponding token sequences along the time axis, the direct comparison between $\mathbf{H}_x$ and $\mathbf{H}_z$ is difficult. As shown in Fig.~1, we address this problem by constructing an alignment matrix $\mathbf{A}\in\mathbb{R}^{S\times N}$ with CTC, where each element $A_{s,n}$ represents the alignment score between the $s$-th speech frame and the $n$-th text token. 

We attach a CTC head to the speech encoder to predict frame-wise posterior probabilities over the token vocabulary $\mathcal{V}$ augmented with a blank symbol $\epsilon$. The CTC head is trained using the source speech $\mathbf{X}$ and transcript $\mathbf{Z}$ with CTC objective $\mathcal{L_{CTC}}$.
Following the standard CTC formulation~\cite{graves2006connectionist}, the forward-backward algorithm provides the posterior probability $\gamma(s,l)$ that speech frame $s$ occupies position $l$ in the extended target sequence $\mathbf{L}=(l_1,\ldots,l_{2N+1})$, where $l_{2n}=z_n$ and the remaining positions are set to $\epsilon$. For stability, we perform the algorithm in the log domain. We retrieve the alignment probabilities associated with the non-blank tokens and construct the soft CTC alignment matrix $\mathbf{A}^{\mathrm{CTC}}\in\mathbb{R}^{S\times N}$:


\begin{equation}
\label{eq:ctc_alignment_matrix}
A^{\mathrm{CTC}}[s,n]
= \frac{\gamma(s,2n)}{\sum_{n'=1}^{N}\gamma(s,2n')}
\end{equation}

Each element $A^{\mathrm{CTC}}[s,n]$ is the normalized alignment probability between the $s$-th speech frame and the $n$-th transcript token. In this manner, CTC provides a monotonic soft token-to-frame mapping. We also consider a hard alignment between speech frames and transcript tokens as an alternative. Specifically, each speech frame is aligned with the transcript token of the highest posterior probability:

\begin{equation}
\label{eq:hard_alignment_matrix}
\mathbf{A}^{\mathrm{CTC}}_{\mathrm{hard}}[s,j]
=
\mathbb{I}
\left[
j
=
\operatorname*{argmax}_{j'}
\gamma(s,2j')
\right],
\end{equation}
where $\mathbb{I}[\cdot]$ denotes the indicator function, which equals $1$ when the condition is satisfied, and $0$ otherwise. Each row of $\mathbf{A}^{\mathrm{CTC}}_{\mathrm{hard}}\in\{0,1\}^{S\times N}$ is therefore a one-hot vector. 

Compared with soft alignment, the hard alignment matrix retains only the most probable token for each frame, reducing ambiguity in the transferred semantic knowledge.


\subsection{Token-to-Frame Knowledge Distillation}
\label{sec:frame_kd}

Given the frame-level speech representations $\mathbf{H}_x\in\mathbb{R}^{S\times d}$ and token-level text representations $\mathbf{H}_z\in\mathbb{R}^{N\times d}$, the alignment matrix $\mathbf{A}\in\mathbb{R}^{S\times N}$ maps the text representations to the speech-frame axis as shown in Fig.~\ref{fig:pipeline}. We then measure the cosine similarity between $\mathbf{H}_x$ and $\mathbf{A}\mathbf{H}_z$ under the Frobenius inner product. The frame-level distillation loss is defined as:

\vspace{-0.5em}
\begin{equation}
\mathcal{L}_{frame} = 1-\frac{ \operatorname{tr}\left(\mathbf{H}_x^{\top} \mathbf{A} \mathbf{H}_z\right)}
{\sqrt{\operatorname{tr}\left(\mathbf{H}_x^{\top}\mathbf{H}_x\right)\operatorname{tr}\left(\mathbf{H}_z^{\top}\mathbf{A}^{\top}\mathbf{A}\mathbf{H}_z\right)}}
\label{eq:trace_align}
\end{equation}
where $\operatorname{tr}(\cdot)$ denotes the matrix trace. This is equivalent to the cosine distance between the vectorized matrices $\mathbf{H}_x$ and $\mathbf{A}\mathbf{H}_z$. We use this global formulation to provide a single utterance-level objective, while the CTC alignment matrix preserves the token-to-frame correspondence in the aligned text representations.

Finally, we combine the frame-level distillation loss with the ST loss, and CTC loss:
\begin{equation}
\mathcal{L} = \lambda_{ST}\mathcal{L}_{ST} + \lambda_{frame}\mathcal{L}_{frame} + \lambda_{CTC}\mathcal{L}_{CTC}.
\label{eq:st_combined}
\end{equation}


Notice that CTC loss is used to train the CTC head only, and the gradients are not propagated to the speech encoder. 


\begin{table}[t]
\centering
\small
\setlength{\tabcolsep}{4pt}
\caption{Statistics of training datasets for each language pair.}
\begin{tabular}{lclrr}
\hline
Pair & Task & Dataset & Duration & Sentences \\
\hline
En-Fr & MT / ST & Libri-Trans & 100h & 47k \\
\hline
En-De & MT / ST & CoVoST2 & 430h & 289k \\
      & MT / ST & MuST-C & 400h & 230k \\
      & MT & NewsCommentary & - & 223k \\
      & MT & EuroParl & - & 1.02M \\
      & MT & WMT14 & - & 4.51M \\

\hline
\end{tabular}
\label{tab:mt_st_stats}
\end{table}

\section{Experiments}
\label{sec:exprs}

\subsection{Datasets}
\label{sec:dataset}

We conduct experiments on two language pairs: English-to-French (En-Fr) and English-to-German (En-De). For both language pairs, we first train an MT model and use its text encoder as the teacher encoder for the subsequent KD+ST training. The details are summarized in Table~\ref{tab:mt_st_stats}. For the En-Fr experiments, we use Libri-Trans \cite{kocabiyikoglu-etal-2018-augmenting} for both MT and ST training. The MT model is trained on the English transcripts and their French translations, while the ST model is trained on English speech, English transcripts, and French translations. For the En-De experiments, we use NewsCommentary \cite{tiedemann-2012-parallel}, EuroParl \cite{koehn-2005-europarl}, and WMT14 \cite{bojar-etal-2014-findings} for MT training. For ST training, we use CoVoST2 \cite{wang21s_interspeech} and MuST-C
\cite{di-gangi-etal-2019-must} for both fine-tuning and evaluation (tst-COMMON for MuST-C). When ST corpora are used in MT training, only the paired source transcripts and target translations are used. We remove sentences containing fewer than 2 or more than 80 words and speech utterances longer than 15 seconds.

\subsection{Experimental Setups}
\label{sec:setups}

For each language pair, we train a CharBERT-mBART50 MT system with a projection layer mapping the 768-dimensional CharBERT representations into the mBART50 space of 1024. The model is fine-tuned on source transcripts and target translations with a batch size of 256 using AdamW and a linear learning-rate scheduler (learning rate from $1\times10^{-7}$ to $1\times10^{-4}$). For En-De, we train the MT model on both the ST and external MT corpora, obtaining 36.44 and 31.50 BLEU on CoVoST2 and MuST-C, respectively. For En-Fr, the Libri-Trans corpus is used to train the MT system and the final BLEU score is 26.17.

We use the fine-tuned CharBERT encoder as the frozen teacher and initialize the mBART50 decoder and projection layer from the MT model. The CTC head and CharBERT share the same character-level source vocabulary, while the MT and ST decoders share the mBART50 BPE vocabulary. We use wav2vec2-base-960 as the student speech encoder and apply the CTC and distillation objectives to its representations. For CTC, we use the output of the 6th encoder layer. A 3-layer convolutional adaptor then performs $8\times$ downsampling to match the encoder and decoder dimensions~\cite{li2021multilingual}. Before alignment, we remove speech frames with a silence probability greater than 0.5. We set $\lambda_{\mathrm{ST}}=\lambda_{\mathrm{CTC}}=1$, since the focus of this work is the frame-level and sequence-level KD objectives. 

We conduct the baselines and the proposed method experiments ourselves, and report case-sensitive detokenized BLEU using SacreBLEU.

\vspace{-0.5em}
\section{Results and Analysis}
\label{sec:results}

\begin{table}[t]
\centering
\caption{Comparison of different training and alignment strategies on En-Fr and En-De.
$\dagger$ indicates a statistically significant improvement over the conventional
Seq.\ KD baseline ($p<0.05$).}
\label{tab:main_results}
\setlength{\tabcolsep}{2.6pt}
\renewcommand{\arraystretch}{1.05}
\small
\begin{tabular}{@{}llccccc@{}}
\hline\hline
ID & System
& $\mathcal{L}_{ST}$
& $\mathcal{L}_{seq}$
& $\mathcal{L}_{frame}$
& $\mathcal{L}_{CTC}$
& BLEU$\uparrow$ \\
\hline

\multicolumn{7}{c}{\textbf{En-De (CoVoST2)}}\\
\hline
1 & ST only
  & \cmark & \xmark & \xmark & \xmark & 18.51 \\
2 & ST + ASR
  & \cmark & \xmark & \xmark & \cmark & 19.77 \\
3 & Seq.\ KD
  & \cmark & \cmark & \xmark & \xmark & 19.21 \\
4 & Ours (Soft)
  & \cmark & \xmark & \cmark & \cmark & 21.47$\dagger$ \\
5 & Ours (Hard)
  & \cmark & \xmark & \cmark & \cmark & \textbf{22.28}$\dagger$ \\
\hline

\multicolumn{7}{c}{\textbf{En-De (MuST-C)}}\\
\hline
6 & ST only
  & \cmark & \xmark & \xmark & \xmark & 20.69 \\
7 & ST + ASR
  & \cmark & \xmark & \xmark & \cmark & 22.59 \\
8 & Seq.\ KD
  & \cmark & \cmark & \xmark & \xmark & 22.30 \\
9 & Ours (Soft)
  & \cmark & \xmark & \cmark & \cmark & 22.96 \\
10 & Ours (Hard)
   & \cmark & \xmark & \cmark & \cmark & \textbf{24.04}$\dagger$ \\
\hline

\multicolumn{7}{c}{\textbf{En-Fr (Libri-Trans)}}\\
\hline
11 & ST only
   & \cmark & \xmark & \xmark & \xmark & 17.30 \\
12 & ST + ASR
   & \cmark & \xmark & \xmark & \cmark & 18.24 \\
13 & Seq.\ KD
   & \cmark & \cmark & \xmark & \xmark & 17.85 \\
14 & Ours (Soft)
   & \cmark & \xmark & \cmark & \cmark & \textbf{20.27}$\dagger$ \\
15 & Ours (Hard)
   & \cmark & \xmark & \cmark & \cmark & 20.15$\dagger$ \\
\hline\hline
\end{tabular}
\end{table}

\subsection{Effectiveness of Proposed Frame-Level Loss}

Table~\ref {tab:main_results} presents results for different training and alignment strategies. The ``ST+ASR'' baseline introduces an auxiliary CTC objective using a dual-decoder architecture with a cross-attention mechanism~\cite{le-etal-2020-dual}. The ``Seq.\ KD'' baseline implements Eq.(\ref{eq:st_seq}). Across all three datasets, our proposed method (Eq.(\ref{eq:st_combined})) outperforms the Seq.\ KD baselines, demonstrating the effectiveness of the proposed frame-level objective. 

Specifically, the proposed hard alignment of Eq.(\ref{eq:hard_alignment_matrix}) outperforms the soft alignment of Eq.(\ref{eq:ctc_alignment_matrix}) on CoVoST2 and MuST-C datasets, and achieves comparable results on Libri-Trans dataset. One possible reason is that the hard alignment removes ambiguity of the soft alignment by assigning non-silence speech frames to single transcript tokens, providing more accurate token-to-frame knowledge transfer.

Table~\ref{tab:combination} further evaluates combining the proposed frame-level KD objective with the conventional sequence-level objective. For the combination experiments, we add one loss term ``$\lambda_{seq}\mathcal{L}_{seq}$'' to Eq.(\ref{eq:st_combined}) and set $\lambda_{\mathrm{frame}}=0.5$ and $\lambda_{\mathrm{seq}}=1-\lambda_{\mathrm{frame}}$. Combining Seq.\ KD with either soft or hard frame-level alignment consistently improves performance over Seq.\ KD alone. In particular, ``Seq.\ KD + Ours (Hard)'' achieves the best performance on all three datasets. These results indicate that the two objectives provide complementary supervision: Seq.\ KD transfers global knowledge, whereas the proposed frame-level KD provides local, fine-grained knowledge.

\begin{table}[t]
\centering
\caption{Combination of the proposed frame-level KD objective with the conventional sequence-level objective. $\dagger$ indicates a statistically significant improvement over
the Seq.\ KD baseline ($p<0.05$).}
\label{tab:combination}
\setlength{\tabcolsep}{5.0pt}
\renewcommand{\arraystretch}{1.05}
\small
\begin{tabular}{@{}lccc@{}}
\hline\hline
System
& CoVoST2
& MuST-C
& Libri-Trans \\
\hline
Seq.\ KD
& 19.21
& 22.30
& 17.85 \\

Seq.\ KD + Ours (Soft)
& 21.92$\dagger$
& 23.83$\dagger$
& 20.39$\dagger$ \\

Seq.\ KD + Ours (Hard)
& \textbf{22.70}$\dagger$
& \textbf{24.75}$\dagger$
& \textbf{20.96}$\dagger$ \\
\hline\hline
\end{tabular}
\end{table}

\vspace{-1.0em}
\subsection{Ablation Study}


We also add the CTC loss to the ``ST only'' system and find that when the CTC loss propagates through the shared speech encoder, BLEU decreases from 18.51 to 15.60, indicating that ASR supervision can interfere with the ST objective. Based on this observation, in our frame-level KD framework, we restrict $\mathcal{L}_{\mathrm{CTC}}$ gradients to the CTC head and prevent them from propagating to the speech encoder.

\vspace{-0.5em}
\section{Conclusion and Future Work}
\label{sec:conclusions}


We have proposed a CTC-based token-to-frame KD framework for ST. Using a CTC-derived alignment matrix, the proposed framework transfers token-level semantic knowledge to speech encoders and consistently achieves better speech translation performance. Moreover, combining sequence-level and our frame-level KD achieves the best results on all datasets, showing the complementary strengths of global and local semantic knowledge. Future work will explore more robust alignment strategies requiring no source transcripts.

\section{Acknowledgment}
This work was supported by JST BOOST JPMJBS2407 and JST NEXUS 251043539.

\bibliographystyle{IEEEbib}
\bibliography{strings,refs}

\end{document}